\documentclass[11pt]{article}
\usepackage[preprint]{acl}
\usepackage{times}
\usepackage{latexsym}
\usepackage[T1]{fontenc}
\usepackage[utf8]{inputenc}
\usepackage{microtype}
\usepackage{inconsolata}
\usepackage{graphicx}
\usepackage{amsmath,amssymb}
\usepackage{booktabs}
\usepackage{algorithm}
\usepackage{algorithmic}

\title{Constraining Autoregressive Language Models to Attested Token Transitions with a Corpus-Built Graph}
\author{Ping. Chen, Chengtao Lin, Wei Ding\\University of Massachusetts Boston\\ping.chen@umb.edu}

\begin{document}
\maketitle

\begin{abstract}
Finite-corpus language modeling offers an opportunity to make local generation constraints explicit rather than learn them entirely through model parameters. We integrate Token-Merged Graphs (TMGs), deterministic transition memories that merge all occurrences of a token and retain attested directed bigrams, into autoregressive language modeling. The integration combines graph-informed embedding initialization, training-time support masking, and a word-piece trie at evaluation and decoding. The WikiText-103 graph occupies 43.4\,MB and covers 95.8\% of shared test transitions, versus 84.3\% for WikiText-2; BookCorpus demonstrates sublinear growth at approximately 1.3B-token construction scale. On PTB, WikiText-2, and WikiText-103, 93--136M-parameter models achieve covered-position constrained perplexities of 14.45, 11.61, and 13.57 with low three-seed variation. Three-seed PTB controls favor graph initialization over random and window-1 word2vec in both constrained settings, with an 8.7--13.9\% reduction under TMG-only scoring; the constraint also applies after unmasked training. Our coverage-aware evaluation separates position selection from support renormalization on a fixed checkpoint. The resulting interface provides compact, inspectable corpus-specific local control and an empirical protocol for evaluating support-constrained language models.
\end{abstract}

\section{Introduction}

An autoregressive language model must learn both which continuations are plausible and how to rank them in context. In a finite training collection, token-bigram support is directly observable: a deterministic scan reveals which adjacent pairs occur. Externalizing this support lets a neural decoder concentrate on contextual ranking, particularly when a compact model operates over a bounded document collection with inspectable output restrictions.

We study this setting using the \emph{Token-Merged Graph} (TMG) \citep{anonymous_tmg}. Each observed tokenizer item has one node, and each attested adjacent pair has one directed edge, regardless of how many documents contain it. The graph externalizes corpus-wide transition support rather than storing passages, hidden states, or extracted facts. On WikiText-103, 119.2M subword tokens become 2.77M distinct edges in a 43.4\,MB graph. Its role here is to define admissible successors separately from their contextual scores.

The motivating use case is \emph{corpus-specific local control}: a specialized model with admissible transitions traceable to a designated collection, such as technical documentation or organizational text. Such collections contain reusable in-domain regularity without approaching general-purpose pretraining scale. Domain corpora already support language-model adaptation \citep{gururangan2020dont}; TMG asks what their explicitly recoverable transition structure contributes. We establish the mechanism on newswire and encyclopedia benchmarks.

The integration separates corpus attestation from contextual preference: graph neighborhoods initialize token representations, observed successors define the training competition, and a word-piece trie refines lexical continuation at inference. The causal Transformer retains the full prefix, so first-order support does not reduce prediction to a bigram model. These operations require no change to Transformer blocks \citep{vaswani2017attention,radford2019language}.

Across PTB, WikiText-2, and WikiText-103, main runs produce stable constrained perplexities of 11.61--14.45 with 93--136M parameters. Three-seed PTB controls show 8.7\% improvement from graph initialization over random initialization and 13.9\% over window-1 word2vec under TMG-only scoring; the ordering holds in every seed and both constrained settings. A separate control establishes post-training constraint compatibility. Graph construction independently scales to approximately 1.3B BookCorpus tokens.

Support constraints demand precise evaluation: excluded targets have zero constrained probability, and position selection and renormalization change perplexity even with unchanged parameters. We report coverage and an all-position diagnostic, then quantify both effects on one checkpoint to make constrained results interpretable.

Our contributions are: (1) a TMG-based decoder integration separating corpus attestation from contextual ranking across initialization, training, and decoding; (2) three-seed evidence for graph-informed initialization, plus ablation and post-training constraint compatibility; and (3) a coverage-aware evaluation protocol quantifying position selection and support renormalization on a fixed checkpoint.

\section{Related Work}
\label{sec:related}

\paragraph{Count-based and retrieval-based memories.}
Classical $n$-gram models estimate probabilities from counts, smoothing unseen events \citep{chen1996empirical}. Continuous caches and pointer models reuse recent observations \citep{grave2017cache,wikitext2016}; $k$NN-LM interpolates probabilities from retrieved contextual representations \citep{khandelwal2019generalization}. RETOMATON links retrieval states through an automaton \citep{pmlr-v162-alon22a}, and infini-gram counts arbitrarily long corpus substrings \citep{liu2024infinigram}. TMG uses bigram \emph{existence} for support and contextual neural prediction for ranking, requiring neither context-vector search nor count interpolation.

\paragraph{Learned lookup memories.}
Recent architectures expand neural capacity through token-indexed memory. SCONE precomputes learned frequent-$n$-gram input embeddings \citep{yu2025scaling}, while DSE retrieves learned embeddings through hashed suffix $n$-grams within Transformer layers \citep{cheng2026conditional}. TMG instead stores Boolean successor support; its entries attest corpus adjacency, while contextual ranking remains neural. This separates the memory's output-admissibility role from learned representation enrichment.

\paragraph{Retrieval and structured knowledge.}
REALM, RAG, and RETRO incorporate retrieved documents or chunks into prediction \citep{guu2020realm,lewis2020retrieval,borgeaud2022improving}. GraphRAG organizes extracted entities and summaries \citep{edge2024graphrag}; LightRAG combines entity--relation graphs with vector retrieval \citep{guo2025lightrag}. Knowledge-enhanced models fuse entity information into representations \citep{peters-etal-2019-knowledge,zhang2019ernie}. TMG supplies directly interpretable token-adjacency support without a learned extractor, rather than retrieved evidence or factual propositions.

\paragraph{Constrained decoding.}
Lexical and grammatical constraints restrict outputs through automata or logical requirements \citep{lu-etal-2021-neurologic,geng-etal-2023-grammar}. Recent work improves tokenizer--grammar alignment and mask construction \citep{park2025flexible}. Local masking differs from sequence-level conditioning \citep{park2024grammar}; sequential Monte Carlo approximates the latter under syntactic and semantic constraints \citep{loula2025syntactic}. TMG automatically derives local support from corpus adjacency and integrates it into initialization and training. Graph convolution \citep{kipf2017semi} supplies initialization, tested against window-1 skip-gram \citep{mikolov2013efficientestimationwordrepresentations}. Our contribution is this integration and its coverage-aware evaluation.

\section{The Token-Merged Graph}
\label{sec:tmg}

\subsection{Definition and construction}

Let $\mathcal{C}=\{T_1,\ldots,T_n\}$ be tokenized training sequences and $\mathcal{V}_{\rm tok}$ the fixed tokenizer vocabulary. Define
\begin{align}
V_T &= \{t\in\mathcal{V}_{\rm tok}:t\text{ occurs in }\mathcal{C}\},\\
E_T &= \{(u,v):(u,v)\text{ occurs adjacently in }\mathcal{C}\}.
\end{align}
The TMG is $\mathcal{G}_T=(V_T,E_T)$. Repeated token occurrences merge into one node and repeated transitions into one edge. Construction records edge multiplicities $c(u,v)$ for initialization pretraining; masking uses only edge existence. Scanning each sequence adds no transitions between distinct sequences (Algorithm~\ref{alg:tmg}, Appendix~\ref{app:construction}).

For a token $u$, its attested successor set is $S_G(u)=\{v:(u,v)\in E_T\}$. The decoder vocabulary $\mathcal{V}_M$ contains the corpus-active token types; it is distinct from the approximately 200k-item \texttt{o200k\_base} tokenizer universe. The implementation uses a \emph{sink fallback}: when $S_G(u)$ is empty, the operational mask allows $\mathcal{V}_M$. This keeps graph-only prediction defined at sequence-terminal tokens. The stored graph remains the set of attested edges; fallback rows are operational exceptions, not additional corpus evidence.

Merging makes support reusable across documents and lets graph pretraining propagate information through shared neighbors. The graph supplies observed local continuations; the Transformer ranks them using the whole prefix. Each graph edge is directly inspectable, and paths can combine edges from different documents to form new sequences.

\subsection{Statistics and storage}
\label{sec:stats}

\begin{table}[t]
\centering
\small
\setlength{\tabcolsep}{3pt}
\begin{tabular}{lrrrrr}
\toprule
Corpus & Sequences & Tokens & Nodes & Edges & Size\\
\midrule
PTB & 42,068 & 1.09M & 10,084 & 0.28M & 1.2\,MB\\
WT2 & 23,767 & 2.45M & 28,702 & 0.65M & 2.8\,MB\\
WT103 & 1,165,029 & 119.2M & 65,583 & 2.77M & 43.4\,MB\\
\bottomrule
\end{tabular}
\caption{Training-split graphs under \texttt{o200k\_base}. Sequences are tokenized lines; sizes are the reported graph storage.}
\label{tab:tmgstats}
\end{table}

WT103 has about 49 times the subword tokens of WT2 but only 4.3 times the edges (Table~\ref{tab:tmgstats}). Mean out-degree over \emph{nodes} is approximately 28, 23, and 42, compared with active vocabularies of 10k--66k types. Frequent hubs can have larger degrees; these node averages do not estimate token-frequency-weighted decoding cost.

Construction takes expected $O(N)$ hash operations and $O(|V_T|+|E_T|)$ storage; shard graphs combine by set union and count addition. Successor retrieval is indexed by token ID, while mask application processes candidates or dense logits. The demonstrated efficiency is compact external storage with no extra neural parameters or forward passes for lookup; runtime savings are not measured.

\subsection{Growth and marginal structural novelty}
\label{sec:growth}

\begin{figure*}[t]
\centering
\includegraphics[width=\textwidth]{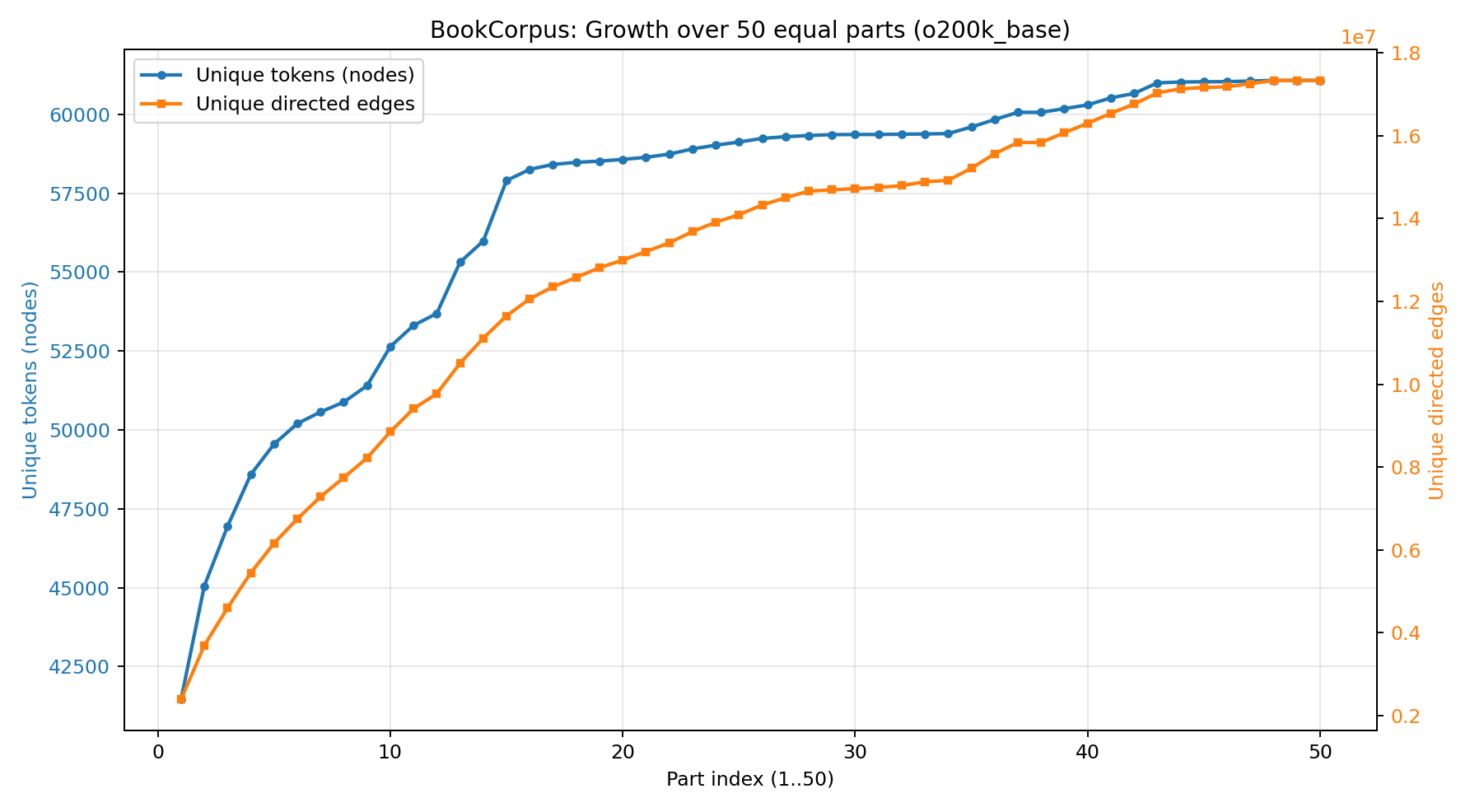}
\caption{Cumulative nodes (left axis) and edges (right axis) while ingesting approximately 1.3B BookCorpus subword tokens in 50 equal-sized parts. This measures graph construction, independently of LM training.}
\label{fig:growth}
\end{figure*}

We characterize how much new structural information an additional collection $C$ contributes to an existing graph $\mathcal{G}_t$:
\begin{equation}
\Delta\mathcal{K}(C)=|V_C\setminus V_t|+\alpha|E_C\setminus E_t|,
\end{equation}
where $\alpha\geq0$ sets the relative weight of new transitions. The corresponding marginal rate is $v_{\rm topo}=\Delta(|V|+\alpha|E|)/\Delta N$. A chosen threshold $\epsilon$ defines an operational notion of structural saturation, $v_{\rm topo}<\epsilon$, for the observed ingestion order. These statistics measure lexical and bigram novelty, rather than the semantic utility of additional documents.

Figure~\ref{fig:growth} examines BookCorpus \citep{7410368}: 11,038 books, approximately 1.3B subword tokens, and 5\,GB of text. The first 2\% contains approximately 42k of the final 61k nodes; subsequent node growth slows substantially. The final graph has approximately 17M edges, about 1.3\% of total token volume. Later increments contribute roughly one new edge per $10^2$--$10^3$ tokens. The late flattening is consistent with known corpus duplication \citep{bandy2021addressing}, rather than establishing complete saturation.

This study demonstrates compact support storage at billion-token construction scale, independently of neural training. Nodes are bounded by $|\mathcal{V}_{\rm tok}|$ and edges by $|\mathcal{V}_{\rm tok}|^2$; the observed sparsity makes the memory practical well below that loose worst-case bound.

\section{A Decoder with TMG Constraints}
\label{sec:model}

The decoder is a 12-layer causal Transformer with width 768, 12 attention heads, and context length 1024. The Transformer blocks are standard. We use TMG for initialization, a training objective, and decoding support.

\subsection{Graph-informed initialization}
\label{sec:init}

A two-layer graph convolutional network \citep{kipf2017semi} aggregates incoming-neighbor information under a contrastive link-prediction objective. The directed aggregation has the form
\begin{equation}
\mathbf{h}^{(l+1)}_v=\sigma\!\left(\mathbf{W}^{(l)}\overline{\mathbf{h}}^{(l)}_{\mathrm{in}(v)}\right),
\end{equation}
where $\overline{\mathbf{h}}_{\mathrm{in}(v)}$ is the mean over incoming neighbors for nodes with positive in-degree. Positive edges are sampled proportional to $c(u,v)^{0.75}$ and negative targets proportional to $\mathrm{freq}(v)^{0.75}$. Pretraining uses four negatives per positive, edge batches of 4096, 500 epochs, and hidden width 256. Flattened sampling reduces concentration on hubs. Normalized graph-derived representations initialize the decoder token table.

Token embeddings thus begin with information from shared transition neighborhoods and remain trainable during contextual LM optimization. Window-1 word2vec tests whether local co-occurrence initialization reproduces the effect (\S\ref{sec:initctl}).

\subsection{Support masking with target preservation}
\label{sec:mask}

Let $\mathbf{z}_t=f_\theta(x_{\leq t})$ be logits over $\mathcal{V}_M$. For a nonempty support $S$, define
\begin{equation}
q_\theta(v\mid x_{\leq t},S)=
\frac{\mathbf{1}[v\in S]\exp z_{t,v}}{\sum_{w\in S}\exp z_{t,w}}.
\label{eq:q}
\end{equation}
The operational support $S_t$ is $S_G(x_t)$, or $\mathcal{V}_M$ at a sink. Training minimizes $-\log q_\theta(y_t\mid x_{\leq t},S_t\cup\{y_t\})$ (Algorithm~\ref{alg:train}). Gold-target preservation handles artificial boundaries when training windows pack distinct sequences whose boundary pair is absent from the graph. It keeps training loss finite and is disabled at evaluation and generation.

\begin{algorithm}[t]
\caption{Training with a graph support mask}
\label{alg:train}
\begin{algorithmic}[1]
\REQUIRE batch $(x,y)$, operational adjacency $\mathbf{A}$, decoder $f_\theta$
\STATE $\mathbf{Z}\leftarrow f_\theta(x)$
\STATE $\mathbf{M}\leftarrow\mathbf{A}[x]$
\STATE $\mathbf{M}\leftarrow\mathbf{M}.\textsc{Scatter}(y,1)$
\STATE $\mathbf{Z}\leftarrow\mathbf{Z}.\textsc{MaskedFill}(\neg\mathbf{M},-\infty)$
\RETURN $\textsc{CrossEntropy}(\mathbf{Z},y)$
\end{algorithmic}
\end{algorithm}

The objective trains relative scores \emph{within} the support. Inadmissible logits receive no direct loss gradient at that position, although shared parameters can still change them. Consequently, masked training need not calibrate a full-vocabulary distribution. This explains why constrained and unconstrained scores can favor different initializations, and why the unmasked-training control is useful.

\subsection{Word-piece trie and decoding}
\label{sec:trie}

We build a prefix trie $\mathcal{T}$ from training-corpus whitespace-delimited word tokenizations, using caps of 5M tokens for PTB and WT2 and 10M for WT103. Its state $s_t$ represents the current lexical prefix; $S_{\mathcal{T}}(s_t)$ contains allowed continuations, with word-initial alternatives available at a completed word boundary. Under the trie segmentation convention, this records admissible word-piece paths rather than grammatical or morphological correctness.

The joint support is
\begin{equation}
S_{\cap,t}=S_t\cap S_{\mathcal{T}}(s_t).
\label{eq:dual}
\end{equation}
When nonempty, it permits only graph-admissible transitions that also extend a trie path. This is a local structural guarantee: at a non-sink predecessor, every generated adjacent pair is attested; the lexical state further restricts word-piece continuation. It does not require a generated sentence or document to occur in the corpus.

If the intersection is empty, Algorithm~\ref{alg:gen} terminates with support-conflict status; no such event was reported in the benchmark runs.

\begin{algorithm}[t]
\caption{Strict support-constrained decoding}
\label{alg:gen}
\begin{algorithmic}[1]
\REQUIRE prompt $x_{1:t_0}$, graph mask $\mathbf{A}$, trie $\mathcal{T}$, decoder $f_\theta$, temperature $\tau>0$, length limit $L$
\STATE $t\leftarrow t_0$; $s\leftarrow\textsc{InitTrieState}(x_{1:t},\mathcal{T})$
\WHILE{$x_t\neq\langle\mathrm{eos}\rangle$ and $t<t_0+L$}
  \STATE $S\leftarrow\mathbf{A}[x_t]\cap\textsc{TrieAllowed}(s,\mathcal{T})$
  \IF{$S=\emptyset$}
    \RETURN $x_{1:t}$ with support-conflict status
  \ENDIF
  \STATE $\mathbf{z}\leftarrow f_\theta(x_{1:t})[-1]/\tau$
  \STATE $\mathbf{z}\leftarrow\mathbf{z}.\textsc{MaskedFill}(\neg S,-\infty)$
  \STATE $x_{t+1}\sim\textsc{Softmax}(\mathbf{z})$
  \STATE $s\leftarrow\textsc{AdvanceTrieState}(s,x_{t+1},\mathcal{T})$; $t\leftarrow t+1$
\ENDWHILE
\RETURN $x_{1:t}$
\end{algorithmic}
\end{algorithm}

Both memories are external to the neural decoder. The TMG is indexed by the last token and the trie by the lexical state, so neither requires retrieval over contextual vectors or another decoder forward pass. This modularity supports constraint-aware training or post-training application to a decoder sharing the model vocabulary and tokenizer.

\section{Coverage-Aware Evaluation}
\label{sec:protocol}

\subsection{Coverage and conditional prediction}

Let $p_\theta$ be the softmax over the model vocabulary and $q_\theta$ its restriction to a nonempty support $S_t$ (Equation~\ref{eq:q}). For recorded evaluation positions $\mathcal{B}$, define $\mathcal{I}_S=\{t\in\mathcal{B}:y_t\in S_t\}$ and coverage $c_S=|\mathcal{I}_S|/|\mathcal{B}|$. The covered-position loss is
\begin{equation}
\mathcal{L}_{\rm ex}(S)=-\frac{1}{|\mathcal{I}_S|}\sum_{t\in\mathcal{I}_S}\log q_\theta(y_t\mid x_{\leq t},S_t).
\end{equation}
It measures conditional prediction among allowed candidates. Graph-edge coverage, $c_G$, separately counts targets with $(x_t,y_t)\in E_T$, without treating sink fallback as an attested edge. Trie-intersected scoring requires admissibility under the actual joint support. Coverage and the scoring support must therefore accompany interpretation of a constrained score.

We retain two additional reported losses:
\begin{align}
\mathcal{L}_{\rm all}&=-\frac{1}{|\mathcal{B}|}\sum_{t\in\mathcal{B}}\log p_\theta(y_t\mid x_{\leq t}),\\
\mathcal{L}_{\rm mix}&=c_S\mathcal{L}_{\rm ex}+(1-c_S)\mathcal{L}_{\rm novel},
\label{eq:mix}
\end{align}
where $\mathcal{L}_{\rm novel}$ is mean unmasked loss on excluded targets. $\mathcal{L}_{\rm all}$ uses ordinary LM normalization on all recorded evaluation positions. The mixed loss is an \emph{all-position diagnostic}: its branch depends on the gold target, so it is not the likelihood of a single normalized distribution or an executable inference fallback. It exposes the cost hidden by excluding uncovered positions.

We report $\exp(\mathcal{L}_{\rm ex})$ as \emph{constrained perplexity}. Character-normalized loss is the scored negative log-likelihood in bits divided by the characters associated with scored tokens. It changes the unit of reporting but retains the support and position-selection conditions; it cannot make different covered subsets directly comparable. Target preservation is never used for these held-out scores.

\subsection{Coverage on shared held-out text}

WikiText-2 and WikiText-103 share validation and test text, providing a useful comparison of training-derived graph coverage on fixed held-out targets.

\begin{table}[t]
\centering
\small
\setlength{\tabcolsep}{4pt}
\begin{tabular}{lrrrr}
\toprule
Training set & Novel positions & \% & $\mathcal{L}_{\rm ex}$ & $\mathcal{L}_{\rm mix}$\\
\midrule
WT2 & 32,146 & 15.70 & 2.468 & 3.566\\
WT103 & 8,576 & 4.19 & 2.597 & 2.838\\
\bottomrule
\end{tabular}
\caption{Reported graph-coverage and loss diagnostics on the shared WikiText test text, seed 44. Seeds 42 and 43 give similar values.}
\label{tab:coverage}
\end{table}

Graph coverage rises from 84.30\% to 95.81\% as training volume increases approximately 49-fold (Table~\ref{tab:coverage}). The novel-target count falls by 73.3\%. The gap between the reported mixed and covered losses decreases from 1.098 to 0.241 nats, a 78\% reduction. The larger collection provides broader graph coverage and a smaller gap between the recorded diagnostics on the same evaluation text.

The conditional loss alone increases slightly, from 2.468 to 2.597. Larger support can introduce additional candidates and newly covered, difficult targets; a covered-only score is therefore not monotonic in corpus size. The mixed diagnostic gives the complementary view, improving from 3.566 to 2.838. These runs change training data, active vocabulary, and optimization schedule as well as coverage, so the loss difference is not a causal estimate of coverage alone. At a fixed scoring support, Equation~\ref{eq:mix} shows why the diagnostic and conditional loss coincide at full coverage.

\subsection{Separating selection and renormalization}
\label{sec:decomp}

Define $\mathcal{L}_{\rm cov}$ as the unmasked loss averaged over the same $\mathcal{I}_S$ as $\mathcal{L}_{\rm ex}$. Then
\begin{align}
\mathcal{L}_{\rm all}-\mathcal{L}_{\rm ex}
&=\underbrace{\mathcal{L}_{\rm all}-\mathcal{L}_{\rm cov}}_{\text{position selection}}
+\underbrace{\mathcal{L}_{\rm cov}-\mathcal{L}_{\rm ex}}_{\text{renormalization}},\label{eq:decomp}\\
\mathcal{L}_{\rm cov}-\mathcal{L}_{\rm ex}
&=-\frac{1}{|\mathcal{I}_S|}\sum_{t\in\mathcal{I}_S}\log p_\theta(S_t\mid x_{\leq t})\geq0.
\end{align}
The renormalization gain is the mean negative log probability mass the original model assigns to the allowed set. Position selection can have either sign. This identity applies to any fixed hard support and checkpoint, making explicit which part of a lower score reflects a changed prediction problem. Section~\ref{sec:nomask} quantifies both terms with a controlled example.

\section{Experiments}
\label{sec:exp}

\paragraph{Benchmarks and splits.}
We use the Mikolov preprocessing of Penn Treebank \citep{ptb1993,mikolov2010recurrent}, with 929k/73k/82k train/validation/test word tokens, and WikiText-2 and WikiText-103 \citep{wikitext2016}. Their training splits contain approximately 2.1M and 103M word tokens, with 33k and 267k word types; WT103 contains over 28k articles. Both WikiText datasets share 217k validation and 245k test word tokens, preserving casing, punctuation, and numbers. Table~\ref{tab:tmgstats} gives sizes after \texttt{o200k\_base} tokenization. Graphs, tries, and initialization pretraining use training text only.

\paragraph{Optimization and reporting.}
We use AdamW, peak learning rate $3\times10^{-4}$ with warm-up and cosine decay to $3\times10^{-5}$, weight decay 0.1, dropout 0.2, clipping at 1.0, and mixed precision. A step processes 131,072 tokens (micro-batch 2, context 1024, 64 accumulation steps). Main runs have budgets of 1,000/2,000/5,000 steps on PTB/WT2/WT103, with early stopping on validation $\mathcal{L}_{\rm ex}$ under TMG+trie, patience 50. The reported parameter counts are 93M/108M/136M, reflecting the corpus-active token tables rather than a full 200k-item neural vocabulary. Unless specified otherwise, results are means and standard deviations over seeds 42, 43, and 44. Appendix~\ref{app:hyper} gives the recorded hyperparameters.

\subsection{Main results}

\begin{table}[t]
\centering
\small
\setlength{\tabcolsep}{5pt}
\begin{tabular}{lrrr}
\toprule
Corpus & Params & PPL$_{\rm ex}$ & Bits/char.\\
\midrule
PTB & 93M & $14.45\pm0.45$ & $0.839\pm0.010$\\
WT2 & 108M & $11.61\pm0.33$ & $0.845\pm0.010$\\
WT103 & 136M & $13.57\pm0.44$ & $0.846\pm0.011$\\
\bottomrule
\end{tabular}
\caption{Main TMG+trie results: covered-position, support-renormalized perplexity and character-normalized loss in bits. Both retain the evaluation conditions of \S\ref{sec:protocol}.}
\label{tab:main}
\end{table}

TMG-LM reaches constrained perplexities of 14.45, 11.61, and 13.57 on the three benchmarks (Table~\ref{tab:main}), with relative seed standard deviations of approximately 3\%. The consistency spans approximately two orders of magnitude in training token volume. Character-normalized conditional losses are also stable, at 0.839--0.846 bits per scored character; the corresponding character perplexities are 1.788, 1.797, and 1.797.

These results establish a stable operating range for corpus-specific constrained prediction in models of 93--136M parameters. Table~\ref{tab:published} situates this compact operating point within the benchmark literature; matched PTB controls below establish comparative gains.

\begin{table*}[t]
\centering
\small
\setlength{\tabcolsep}{6pt}
\begin{tabular}{lrrrrrr}
\toprule
& \multicolumn{2}{c}{PTB} & \multicolumn{2}{c}{WT2} & \multicolumn{2}{c}{WT103}\\
\cmidrule(lr){2-3}\cmidrule(lr){4-5}\cmidrule(lr){6-7}
Model & Parameters & PPL & Parameters & PPL & Parameters & PPL\\
\midrule
\multicolumn{7}{l}{\emph{Benchmark-trained, unrestricted, word-level models}}\\
Tied variational LSTM + augmented loss & 24M & 73.2 & 28M & 87.0 & -- & --\\
AWD-LSTM & 24M & 57.3 & 33M & 65.8 & -- & --\\
AWD-LSTM + cache & 24M & 52.8 & 33M & 52.0 & -- & --\\
AWD-LSTM-MoS + PDR & 22M & 53.8 & 35M & 60.5 & -- & --\\
Transformer-XL & -- & -- & -- & -- & 257M & 18.3\\
Segatron-XL & -- & -- & -- & -- & 257M & 17.1\\
$k$NN-LM + cache & -- & -- & -- & -- & 247M & 15.79\\
RETOMATON & -- & -- & -- & -- & -- & 16.08\\
\midrule
\multicolumn{7}{l}{\emph{Zero-shot GPT-2, benchmark-unit-normalized reported perplexities}}\\
GPT-2 large & 762M & 40.31 & 762M & 19.93 & 762M & 22.05\\
GPT-2 XL & 1,542M & 35.76 & 1,542M & 18.34 & 1,542M & 17.48\\
\bottomrule
\end{tabular}
\caption{Published benchmark reference values \citep{inan2016tying,merity2018regularizing,brahma-2019-improved,dai-etal-2019-transformer,bai2021segatron,khandelwal2019generalization,pmlr-v162-alon22a,radford2019language}. Tokenization, training, and scoring differ from TMG-LM's covered-position, support-renormalized evaluation. GPT-2 values use benchmark-normalized units; RETOMATON's plotted evaluation split is unspecified. Matched PTB controls provide comparative evidence.}
\label{tab:published}
\end{table*}

\subsection{Component ablation}

\begin{table}[t]
\centering
\small
\begin{tabular}{lc}
\toprule
Setting (PTB, seed 42) & PPL$_{\rm ex}$\\
\midrule
TMG + trie + GCN initialization & 14.96\\
Trie removed, same checkpoint & 20.81\\
Without GCN initialization & 15.21\\
\bottomrule
\end{tabular}
\caption{Main-configuration ablation. All rows retain the TMG training mask; scores follow their indicated evaluation supports.}
\label{tab:ablation}
\end{table}

In the main configuration, trie-intersected scoring gives 14.96 versus 20.81 when the trie is removed from the same checkpoint (Table~\ref{tab:ablation}). The trie refines bigram-admissible alternatives using lexical prefix state, changing the prediction support. This contrast demonstrates the role of support refinement; it does not isolate an improvement in full-vocabulary likelihood. Removing graph initialization gives 15.21, a smaller change in this run. The separate three-seed initialization control provides a more consistent test of the graph prior.

\subsection{Training dynamics}

\begin{figure*}[t]
\centering
\includegraphics[width=\textwidth,trim=0 0 0 85,clip]{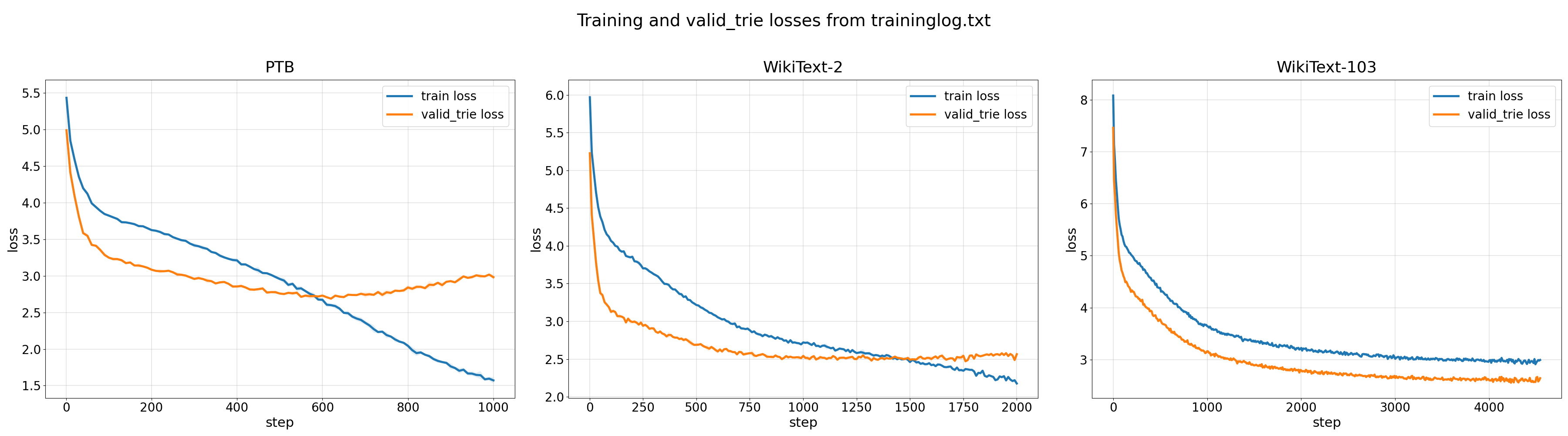}
\caption{Recorded training and validation loss trajectories on PTB, WT2, and WT103, averaged over seeds 42--44. Validation uses covered-position TMG+trie scoring.}
\label{fig:dyn}
\end{figure*}

Figure~\ref{fig:dyn} shows rapid initial improvement and smooth optimization across all three corpora. PTB and WT2 reach their best validation region early; WT103 retains stable training and validation trajectories through its step budget.

\section{Controlled Evidence}
\label{sec:controls}

The PTB controls address two distinct questions: can a trained unmasked model use the constraint, and does graph-informed initialization improve constrained prediction? They use a separate control configuration whose absolute scores differ from the main runs and ablation. We interpret contrasts within each control setting.

\begin{table*}[t]
\centering
\small
\setlength{\tabcolsep}{6pt}
\begin{tabular}{lccc}
\toprule
PTB control & Raw PPL & TMG scoring & TMG+trie scoring\\
\midrule
\multicolumn{4}{l}{\emph{(a) Post-training constraint use, seed 42, GCN initialization}}\\
Trained with TMG mask & 517.70 & -- & 36.02\\
Trained without mask & 50.52 & -- & 33.59\\
Same checkpoint, covered targets, full softmax & 41.25 & -- & --\\
\midrule
\multicolumn{4}{l}{\emph{(b) Initialization, three seeds, trained with TMG mask}}\\
TMG-GCN & $602.7\pm5.4$ & $\mathbf{20.75}\pm0.11$ & $\mathbf{35.97}\pm0.23$\\
Random & $525.5\pm39.8$ & $22.72\pm0.22$ & $40.00\pm0.50$\\
word2vec, window 1, 768 dimensions & $486.6\pm18.3$ & $24.10\pm0.37$ & $42.70\pm0.81$\\
\bottomrule
\end{tabular}
\caption{PTB controls. Raw PPL is $\exp(\mathcal{L}_{\rm all})$, except the covered-target row. Constrained columns are distinct scoring settings; initialization comparisons are within columns.}
\label{tab:controls}
\end{table*}

\subsection{Using TMG after unmasked training}
\label{sec:nomask}

Applying TMG+trie to the unmasked model gives constrained perplexity 33.59, compared with 36.02 for the mask-trained model (Table~\ref{tab:controls}a). The memory is thus usable after training. Unmasked training retains an unrestricted prediction objective; masked training specializes to admissible candidates. This single-seed result establishes compatibility with ordinary training; differing checkpoint selection precludes attributing the score difference solely to the training mask.

The same unmasked checkpoint also makes the metric decomposition concrete. Its ordinary perplexity is 50.52. Selecting covered targets while retaining the full softmax gives 41.25, an 18.4\% reduction. Renormalizing on those targets gives 33.59, a further 18.6\% reduction. In loss units, the two terms of Equation~\ref{eq:decomp} are approximately 0.203 and 0.205 nats. Together they lower reported perplexity by approximately 33\% without changing model parameters.

\subsection{Graph initialization versus simpler alternatives}
\label{sec:initctl}

Table~\ref{tab:controls}b holds the control training setup fixed and varies the token-table initialization. Window-1 skip-gram word2vec uses the same PTB training corpus and 768-dimensional vectors, giving a natural co-occurrence alternative to graph pretraining.

Graph initialization has the lowest constrained perplexity in both reported scoring settings. Under TMG-only scoring, it improves over random initialization from 22.72 to 20.75 (8.7\%) and over word2vec from 24.10 to 20.75 (13.9\%). Under TMG+trie scoring, the corresponding improvements are from 40.00 to 35.97 (10.1\%) and from 42.70 to 35.97 (15.8\%). The ordering holds in every seed. Between-initialization gaps substantially exceed the reported seed variation: GCN standard deviations are 0.11 and 0.23, compared with absolute gaps of 1.97--6.73.

The repeated within-setting ordering supports graph pretraining as a useful initialization for constrained ranking. Appendix~\ref{app:metrics} details the scoring conventions.

Unconstrained scoring reverses the ordering: word2vec gives 486.6, random 525.5, and GCN 602.7. The initialization advantage is specific to admissible-continuation ranking, the intended objective. Together with post-training compatibility, these controls identify two useful operating choices for the memory.

\section{Significance and Application Scope}
\label{sec:comparability}

\paragraph{A useful scale for finite-corpus modeling.}
Bounded collections can contain millions of tokens and recurring specialized terms without supporting broad foundation-model training. The decoder uses their recurring transitions as explicit, reusable local structure. PTB and WT2 test small collections, WT103 a larger one; BookCorpus separately tests memory construction at scale.

For document-specific autocompletion, including internal documentation, the prospective benefit is an auditable admissibility rule. Full-prefix scores choose among permitted continuations, and graph paths can recombine attested edges across documents. The unmasked-model control demonstrates that this interface can be applied after training; held-out coverage quantifies how broadly its local rule applies.

\paragraph{Why intrinsic evaluation matters.}
The contribution concerns a predictive distribution and an explicit admissibility rule. Coverage measures support transfer to held-out text; within-setting initialization controls test conditional ranking; and the unmasked control tests post-training use. The fixed-checkpoint decomposition isolates score reductions caused by selection and renormalization. PTB and WikiText also support research on contextual models and external memories \citep{merity2018regularizing,dai-etal-2019-transformer,khandelwal2019generalization,pmlr-v162-alon22a}. Together, compact storage, stable prediction, and consistent initialization gains establish useful language-modeling behavior at finite-corpus scale.

\section{Conclusion}

We integrate corpus-built Token-Merged Graphs into a standard autoregressive decoder through initialization, training, and decoding constraints. Experiments establish stable constrained prediction across three benchmarks; PTB controls show consistent gains over random and window-1 word2vec initialization, and compatibility with an unmasked model. A billion-token construction study demonstrates sparse memory growth independently of neural training. Coverage-aware evaluation separates learned ranking from position selection and renormalization. Together, these results establish a measurable, inspectable interface between corpus support and contextual prediction.

\section*{Limitations}

The neural evidence concerns English finite-corpus modeling with 93--136M-parameter models; BookCorpus establishes graph-construction scalability. General-purpose pretraining, organizational corpora, and downstream applications extend beyond the evaluated setting. Three-seed initialization controls complement a single-seed post-training compatibility test; comparisons are interpreted within their recorded configurations.

Conditional scores characterize prediction on admissible targets, so coverage remains essential when applying corpus-derived support under distribution shift. Sink fallback and support-conflict handling define the operational boundary of edge attestation. Appendices~\ref{app:hyper} and \ref{app:metrics} give the available experimental specification and detailed scoring conventions.

\section*{Ethical Considerations}

Corpus-derived support makes local constraints inspectable, but attested transitions do not ensure factuality, privacy, fairness, or safe content. Sensitive strings and corpus biases can remain in the graph, trie, and trained model. Use with internal documents requires appropriate access control and data governance; the memory is not a privacy mechanism. Text injection can also add permitted transitions, making corpus provenance and controlled graph updates relevant.

The graphs use only training text. PTB follows its applicable LDC terms, WikiText its distributed license, and BookCorpus the release described by \citet{7410368}, whose documentation and consent issues are discussed by \citet{bandy2021addressing}. The tokenizer software is MIT-licensed. Deterministic graph construction avoids learned knowledge extraction, but no comparative carbon or end-to-end runtime measurements are reported.

\bibliography{tmg_refs_revised}

\appendix

\section{Hyperparameters and Environment}
\label{app:hyper}

\begin{table*}[t]
\centering
\small
\begin{tabular}{lccc}
\toprule
Hyperparameter & PTB & WT2 & WT103\\
\midrule
Tokenizer & \texttt{o200k\_base} & \texttt{o200k\_base} & \texttt{o200k\_base}\\
Context length & 1024 & 1024 & 1024\\
Micro-batch $\times$ accumulation & $2\times64$ & $2\times64$ & $2\times64$\\
Tokens per step & 131,072 & 131,072 & 131,072\\
Layers / heads / width & 12 / 12 / 768 & 12 / 12 / 768 & 12 / 12 / 768\\
Dropout & 0.2 & 0.2 & 0.2\\
Optimizer & AdamW & AdamW & AdamW\\
Peak / minimum learning rate & $3\times10^{-4}$ / $3\times10^{-5}$ & same & same\\
Warm-up / decay steps & 100 / 1000 & 100 / 1000 & 200 / 4000\\
Weight decay & 0.1 & 0.1 & 0.1\\
Maximum steps & 1000 & 2000 & 5000\\
Evaluation interval / batches & 10 / 100 & 10 / 100 & 10 / 100\\
Gradient clipping & 1.0 & 1.0 & 1.0\\
Early-stop patience / minimum delta & 50 / $10^{-5}$ & same & same\\
Mixed precision & yes & yes & yes\\
Training constraint & TMG mask & same & same\\
Selection metric & $\mathcal{L}_{\rm ex}$, TMG+trie & same & same\\
Trie used at & validation / test / generation & same & same\\
\midrule
GCN hidden size / layers / epochs & 256 / 2 / 500 & same & same\\
GCN learning rate / weight decay / dropout & $10^{-3}$ / $10^{-4}$ / 0.1 & same & same\\
Negatives / edge batch & 4 / 4096 & same & same\\
Positive / negative sampling exponents & 0.75 / 0.75 & same & same\\
Export normalization & $L_2$ & $L_2$ & $L_2$\\
Trie token cap & 5M & 5M & 10M\\
\bottomrule
\end{tabular}
\caption{Recorded hyperparameters for the main experiments.}
\label{tab:hyper}
\end{table*}

The recorded software environment is Python 3.10, PyTorch 2.3.1, and tiktoken 0.12. Hardware is a dual-socket Intel Xeon Gold 6326 server with 64 logical cores and eight 46\,GB NVIDIA L40S GPUs, driver 550, and CUDA 12.4. This lists available hardware, not measured aggregate GPU utilization. Seeds are 42, 43, and 44. The word2vec control uses PTB training text, skip-gram, window 1, and 768-dimensional embeddings.

The GCN hidden representation has width 256 and the decoder has width 768. These are distinct architectural dimensions. The dimensional export mapping used to initialize the decoder table is not included in the experiment specification. Handling of held-out tokenizer IDs outside the active model vocabulary is also unspecified; the loss definitions refer to the recorded evaluation targets in the model's representation.

\section{Metric and Support Details}
\label{app:metrics}

For the support $S_t$ used by a score, covered positions are those where the gold target is admissible. Strict graph-edge coverage instead requires $(x_t,y_t)\in E_T$. Operational sink fallback, trie intersections, and lexical state can make these sets differ. Gold insertion is a training operation only. A reported covered-position score must not be interpreted as a full-test likelihood or as asserting that every excluded target is linguistically invalid.

With novel fraction $f$, the mixed diagnostic obeys
\begin{equation}
\mathcal{L}_{\rm novel}=\frac{\mathcal{L}_{\rm mix}-(1-f)\mathcal{L}_{\rm ex}}{f}.
\end{equation}
This reconstruction requires the exclusion fraction for the actual scoring support. Graph-edge novelty and joint-mask exclusion need not coincide, so Table~\ref{tab:coverage}'s graph counts are not substituted for unreported joint-support counts.

The mixed diagnostic is not normalized as a target-wise distribution. If a nonempty proper support has mass $a=p_\theta(S_t\mid x_{\leq t})$, choosing $q_\theta(y_t)$ for $y_t\in S_t$ and $p_\theta(y_t)$ otherwise yields total mass $1+(1-a)$. A deployable probabilistic fallback would instead need a normalized mixture with a gate determined without the gold target. No such new mixture experiment is reported here.

\paragraph{Interpreting the control scoring columns.}
For a common target subset $\mathcal{I}$ admissible under nested supports $S'_t\subseteq S_t$, renormalization implies
\begin{equation}
-\log q_\theta(y_t\mid S'_t)\leq-\log q_\theta(y_t\mid S_t)\quad(t\in\mathcal{I}).
\end{equation}
The initialization-control columns have larger TMG+trie scores than TMG-only scores. They therefore cannot represent a nested-support comparison on an identical scored-position set with otherwise identical scoring. Each column is interpreted as a separate evaluation setting, and only within-column initialization contrasts are used. Their scored-target counts are not specified, so their difference is not attributed to a marginal trie effect. The main-configuration ablation is a separate evaluation.

Character-normalized conditional loss divides the total scored negative log-likelihood in bits by the number of characters associated with the scored tokens. Character perplexity is $2^{\mathrm{BPC}}$. Neither this conversion nor a per-token conversion removes position exclusion or changes the constrained probability into an ordinary full-text likelihood.

\section{Construction Details}
\label{app:construction}

Algorithm~\ref{alg:tmg} gives the deterministic single-pass construction used for the graph. Edge multiplicities support initialization pretraining; masking uses edge existence.

\begin{algorithm}[t]
\caption{Training-corpus TMG construction}
\label{alg:tmg}
\begin{algorithmic}[1]
\REQUIRE tokenized training sequences $\mathcal{C}$
\STATE $V_T\leftarrow\emptyset$; $E_T\leftarrow\emptyset$; $c\leftarrow0$
\FOR{each $T=(t_1,\ldots,t_L)\in\mathcal{C}$}
  \STATE $V_T\leftarrow V_T\cup\{t_1,\ldots,t_L\}$
  \FOR{$i=1,\ldots,L-1$}
    \STATE $E_T\leftarrow E_T\cup\{(t_i,t_{i+1})\}$
    \STATE $c(t_i,t_{i+1})\leftarrow c(t_i,t_{i+1})+1$
  \ENDFOR
\ENDFOR
\RETURN $\mathcal{G}_T=(V_T,E_T)$, $c$
\end{algorithmic}
\end{algorithm}

\section{AI Assistance}
LLM-based tools were used for coding assistance, literature discovery, and manuscript editing. The authors are responsible for the research questions, experimental results, source verification, and conclusions.

\end{document}